\documentclass[letterpaper]{article}
\usepackage{aaai2027}
\usepackage[hyphens]{url}
\usepackage{graphicx}
\usepackage{natbib}
\usepackage{caption}
\usepackage{array}
\usepackage{booktabs}
\usepackage{multirow}
\usepackage{amsmath}
\usepackage{amssymb}

\begin{document}


\title{QS-Graph: Query-Shot Augmentation and Graph Hyperlink Expansion for Large-Scale Tool Retrieval}
\author{Zhoucai Tang, Xiangpeng Li\corresponding, Yuan Su, Deqiang Ouyang, Ning Wang}
\affiliations{
Chongqing University\\
tangzc@stu.cqu.edu.cn, xiangpengli.cs@gmail.com, suyuan25@cqu.edu.cn\\
deqiangouyang@cqu.edu.cn, nwang5@cqu.edu.cn
}
\maketitle

\begin{abstract}
Large language model (LLM)-based agents increasingly rely on external tools to solve complex tasks, making accurate tool retrieval from large-scale repositories essential. However, existing retrieval methods face two key limitations: the semantic mismatch between user queries and tool documents, and the failure to exploit structural dependencies among tools. We introduce QS-Graph, a training-free framework that addresses both limitations. Query-Shot Augmentation adaptively groups example queries into document-anchored intent prototypes, preserving diverse ways in which a tool may be requested. Graph Hyperlink Expansion aggregates these prototypes into a tool-level representation, propagates it over hierarchical and collaborative relations, and injects the resulting structural residual into each prototype. Both enrichment operations are performed at index time, so online retrieval requires only one query encoding, vector search, and lightweight prototype aggregation, without LLM calls or graph traversal. Using query-shots sampled from historical queries, QS-Graph achieves performance competitive with the supervised state of the art on ToolBench without fine-tuning the embedding model. Furthermore, using only synthetic query-shots, QS-Graph outperforms existing baselines across the Web, Code, and Customized domains in ToolRex.
\end{abstract}

\begin{links}
    \link{Code}{https://github.com/chocay/QS-Graph}
\end{links}


\begin{figure}[t]
\centering
\includegraphics[width=\columnwidth]{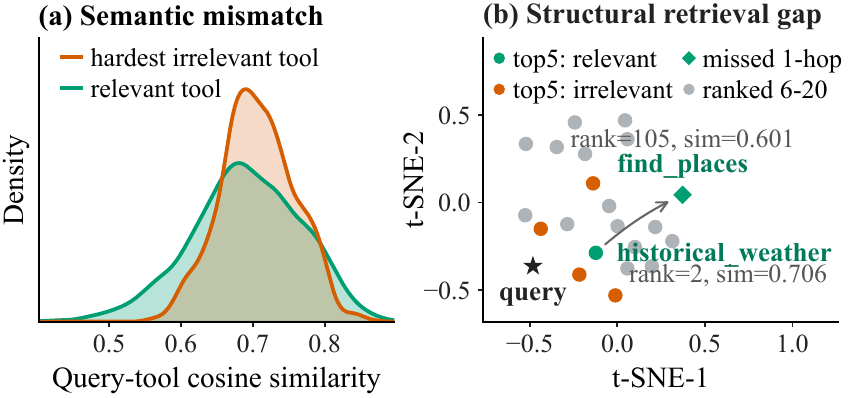}
\caption{Two failure modes of dense tool retrieval with BGE-base-en-v1.5 on ToolBench G1. (a) Relevant query--tool pairs substantially overlap with their hardest irrelevant tools in cosine similarity, causing 62.4\% of relevant pairs to be outranked. (b) For query \#38411, \texttt{historical\_weather} is retrieved at rank 2, whereas its one-hop dependency \texttt{find\_places} is missed at rank 105 despite being required to resolve the queried location. While the t-SNE coordinates are qualitative, ranks and cosine similarity scores are computed in the original embedding space.}
\label{fig:motivation}
\end{figure}


\section{Introduction}

External tools extend the capabilities of LLMs beyond their parametric knowledge by providing access to search engines, software services, and executable APIs. Toolformer learns when and how to invoke such APIs, ReAct interleaves reasoning with actions, and HuggingGPT coordinates specialized models to solve multi-step tasks~\cite{schick2023toolformer,yao2022react,shen2023hugginggpt}. Systems such as ToolLLM and Gorilla further scale tool use to large and evolving API collections~\cite{qin2024toolllm,gorilla}. As these collections grow, a tool-augmented agent must first retrieve a small set of relevant tools before planning or execution, making retrieval a critical interface between user intent and tool use.

Tool retrieval remains difficult because user requests and tool documents expose different views of the same functionality. Users describe goals in natural language, whereas tool documents emphasize names, parameters, and implementation-oriented descriptions. Query generation and iterative LLM feedback improve retrieval by reformulating user requests~\cite{kachuee2025improving,xu2024enhancing}, while document expansion predicts likely queries or enriches under-documented tools with usage-oriented content~\cite{nogueira2019document,chen2024re,lu2026tools}. These approaches reduce semantic mismatch, but they still represent each tool independently and therefore cannot exploit relations among tools.

This independence is restrictive for multi-tool tasks, where the required tools often share category, dependency, or co-usage relations. Tool graphs have consequently been used to search execution paths~\cite{liu2024controlllm} and encode directed dependencies for downstream planning~\cite{gao2026graft}, while learned graph encoders have been incorporated into trained retrievers~\cite{lin2025masstool}. Parameter-free graph convolution also provides a direct way to inject dependency information into tool retrieval~\cite{gao2025tool}. However, aggregating neighborhood information can dilute the query-aligned semantics of an individual tool. Effective structural enrichment must therefore incorporate relational evidence while explicitly preserving each tool's own representation. Figure~\ref{fig:motivation} illustrates two complementary retrieval failures: semantic mismatch makes relevant tools difficult to distinguish from hard negatives, while independent ranking overlooks structurally related tools with weak direct query alignment.

Our core insight is that both challenges can be addressed at index time. We introduce \textbf{QS-Graph}, a training-free framework that enriches each tool along textual and structural dimensions. A query-shot is an example query that captures how a user may request a tool. Query-shots are synthesized from the tool document at cold start or sampled from historical query-tool associations when available. \emph{Query-Shot Augmentation} adaptively groups these shots into document-anchored intent prototypes, preserving distinct ways in which the tool may be requested. \emph{Graph Hyperlink Expansion} aggregates these intent prototypes according to their cluster support, propagates the resulting tool-level representation over hierarchical and collaborative relations, and injects the structural residual into each prototype. Both stages are completed during indexing, so online retrieval requires only one query encoding, vector search, and lightweight prototype aggregation, without LLM calls or graph traversal. To summarize, our contributions are threefold:
\begin{itemize}
\item We formulate tool retrieval as a dual enrichment problem and develop a training-free framework that combines user-facing textual evidence with structural relations entirely at index time.
\item We introduce Query-Shot Intent Fusion to preserve diverse usage intents as document-anchored prototypes and Residual Graph Propagation to incorporate structural evidence while preserving intent-specific semantics.
\item We evaluate QS-Graph on ToolBench and ToolRex. Without fine-tuning the embedding model, QS-Graph achieves state-of-the-art results at $K=5$ and $K=10$ with sampled query-shots on ToolBench and across all three ToolRex domains with synthetic query-shots.
\end{itemize}



\section{Related Work}
\label{sec:related}

\subsection{Tool Use and Retrieval for Agents}

Large and evolving tool repositories make retrieval a distinct upstream problem for tool-using agents. ToolRet shows that models effective on conventional information-retrieval benchmarks can still struggle to match user intents with tools~\cite{shi2025toolret}.

Existing methods approach this problem through discriminative, generative, or agentic retrieval. MassTool learns query--tool matching with a two-tower architecture and query-centric graph convolution~\cite{lin2025masstool}, whereas ToolGen represents tools as dedicated tokens and unifies retrieval and calling as generation~\cite{wang2025toolgen}. Meta-Tool follows a hypothesize--retrieve--invoke process for open-world function calling~\cite{qin2025metatool}. Other systems place retrieval inside an iterative decision process: DTDR updates candidates as the tool-calling plan evolves, and AnyTool performs hierarchical search with self-reflection~\cite{patel2026dynamic,du2024anytool}. QS-Graph instead retains a standard dense retriever and enriches its indexed representations without encoder fine-tuning or online LLM calls.

\subsection{Textual Enrichment for Retrieval}

Textual enrichment addresses semantic mismatch from either the corpus or query side. On the corpus side, Doc2query established document expansion through predicted queries~\cite{nogueira2019document}, and Re-Invoke adapts this idea to tools by generating diverse invocation queries from tool documentation~\cite{chen2024re}. EASYTOOL standardizes verbose tool documentation, while ToolRex expands under-documented tools with usage-oriented content~\cite{yuan2025easytool,lu2026tools}. Related retrieval work enriches documents through factual decomposition or learned sparse lexical expansion~\cite{li2025context,formal2021sparse}.

Query-side methods instead reformulate each request. HyDE generates a hypothetical document before dense retrieval~\cite{gao2023precise}; LLM-based query generation and iterative feedback produce or refine retrieval queries for tools~\cite{kachuee2025improving,xu2024enhancing}. QS-Graph performs its enrichment on the corpus side but, unlike conventional document expansion, retains multiple query intents as document-anchored prototypes. It then adds relational evidence to those prototypes at index time, leaving online retrieval free of LLM generation.

\begin{figure*}[t]
\centering
\includegraphics[width=\textwidth]{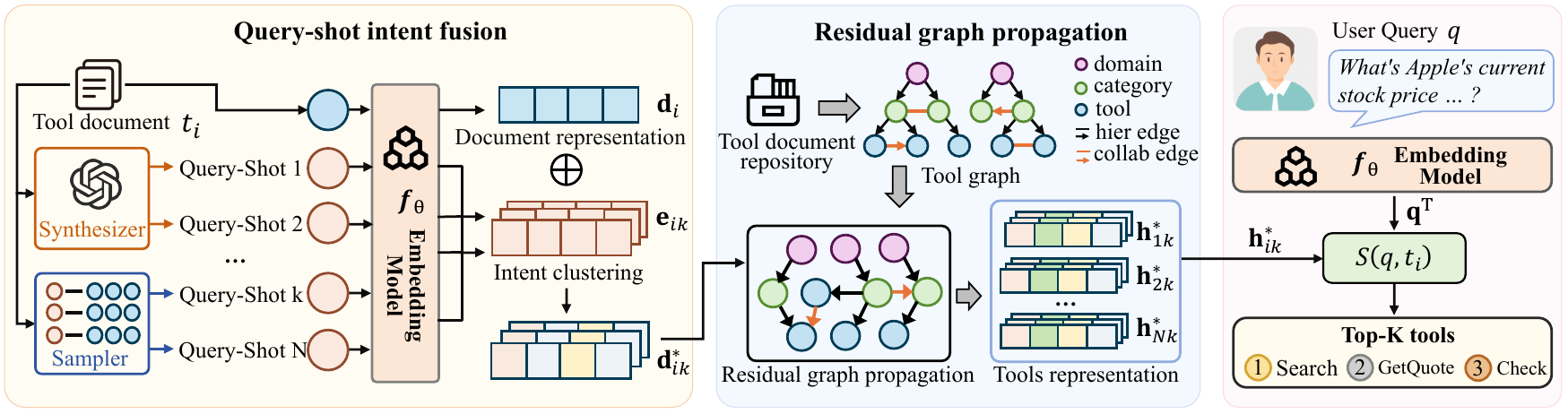}
\caption{Overview of QS-Graph. Query-Shot Intent Fusion adaptively clusters synthetic or sampled query-shots into intent prototypes $\{\mathbf{e}_{ik}\}_{k=1}^{K_i}$ and fuses each prototype with the document representation $\mathbf{d}_i$. Residual Graph Propagation operates on their cluster-support-weighted tool-level aggregation, propagating it over hierarchical and collaborative edges and injecting the resulting structural residual into each intent-specific representation through a gate. All tool representations are precomputed. At inference, the similarities between the user query $\mathbf{q}$ and a tool's prototypes are smoothly aggregated to determine its retrieval score.}
\label{fig:framework}
\end{figure*}

\subsection{Structure-Aware Tool Retrieval}

Structure-aware retrieval exploits relations before the candidate set is finalized. More broadly, GraphRAG organizes corpus entities for query-focused summarization, and G-Retriever retrieves subgraphs for textual graph question answering~\cite{edge2024local,he2024g}. In the tool domain, Graph RAG-Tool Fusion combines vector retrieval with graph traversal to recover dependent tools~\cite{lumer2025graph}. These methods establish the value of structure but require graph-aware processing during retrieval or generation.

Tool Graph Retriever (TGR) is more closely related to our setting: it constructs a tool dependency graph and applies parameter-free graph convolution to tool representations~\cite{gao2025tool}. QS-Graph differs in two respects. It propagates over a heterogeneous domain-category-tool hierarchy augmented with collaborative tool edges, and it uses an explicit residual path to control how much of each tool's original semantics is retained. The resulting prototype representations are precomputed, so online retrieval requires only vector search and lightweight prototype aggregation.

Graphs also support downstream tool planning, a distinct stage from candidate retrieval. GRAFT internalizes dependency graphs with graph tokens~\cite{gao2026graft}, GTool supplies graph-encoded structural information to an LLM planner~\cite{chen2025gtool}, and ControlLLM searches solution paths over a predefined tool graph~\cite{liu2024controlllm}. These methods optimize tool composition after or during selection; QS-Graph uses graph structure to improve which tools enter the candidate set in the first place.

Across prior work, retrieval is improved at three stages: query reformulation before search~\cite{gao2023precise,kachuee2025improving,xu2024enhancing}, corpus expansion during indexing~\cite{nogueira2019document,chen2024re,lu2026tools}, and graph-aware relation modeling~\cite{lumer2025graph,gao2025tool,lin2025masstool}. These choices leave complementary limitations: online reformulation adds inference-time computation, independent expansion omits cross-tool evidence, and structural aggregation must preserve tool-specific semantics. QS-Graph addresses all three at index time using document-anchored intent prototypes and controlled residual propagation, while retaining conventional dense-search inference.



\section{Methodology}
\label{sec:method}

\subsection{Problem Formulation}

Large-scale tool retrieval aims to identify, from a repository of candidate tools, the tools required to fulfill a user's natural-language request. Formally, let $\mathcal{T}=\{t_1,t_2,\ldots,t_N\}$ denote a corpus of $N$ candidate tools. Each tool $t_i$ is represented by a structured textual document $d_i$. The document is assembled from available fields such as the tool name and category. It also includes a functional description, parameters, and metadata. Given a user query $q$, let $\mathcal{T}^{+}(q)\subseteq\mathcal{T}$ be the set of \emph{ground-truth tools} required to fulfill it. The task is to rank the candidates and return a top-$K$ set $\mathcal{T}_K(q)$ that covers as many tools in $\mathcal{T}^{+}(q)$ as possible.

\subsection{Method Overview}

We present QS-Graph, a training-free framework that combines Query-Shot Augmentation for textual enrichment with Graph Hyperlink Expansion for structural enrichment. Here, \emph{training-free} means that the embedding model does not need to be fine-tuned on tool-retrieval data. Query-Shot Intent Fusion adaptively groups query-shots into document-anchored intent prototypes. Residual Graph Propagation takes their cluster-support-weighted tool-level aggregation as input, propagates it over the relation graph, and injects the resulting structural residual into each intent-specific representation through a gate. Both operations are performed at index time, so online retrieval requires only one query encoding, vector search, and lightweight prototype aggregation. Figure~\ref{fig:framework} illustrates the overall framework of QS-Graph.

\subsection{Query-Shot Augmentation}
\label{sec:queryshot}

Tool documents describe capabilities through structured technical fields, whereas users formulate their requests in natural language. Inspired by the document-to-query expansion paradigm of Doc2query~\cite{nogueira2019document}, we associate each tool with example user queries, termed \emph{query-shots}, to capture how its functionality may be requested.

\subsubsection{Query-Shot Generation}

For each tool $t_i$, we construct a query-shot set $\mathcal{Q}_i=\{q_{ij}\}_{j=1}^{M_i}$ through either synthesis or sampling. Here, $q_{ij}$ denotes the $j$-th query-shot for $t_i$. The value $M_i$ is the number of query-shots assigned to $t_i$.

\emph{Synthetic query-shots.} At cold start, historical user queries are unavailable. We therefore use the DeepSeek-V4-Pro large language model~\cite{deepseekai2026deepseekv4} to generate diverse hypothetical queries from each tool document. These queries cover different use cases, specificity levels, and user intents. The supplementary material provides the synthesis procedure and prompt templates.

\emph{Sampled query-shots.} When historical query records or labeled training data are available, each query $q'$ in these data is paired with every tool in its ground-truth set $\mathcal{T}^{+}(q')$. These associations form query-tool pairs. For each $t_i$, we sample the user queries paired with it as query-shots. We restrict sampling to the training split to prevent test leakage.

\subsubsection{Query-Shot Intent Fusion}
\label{sec:attr}
Multiple query-shots may describe distinct usage intents of the same tool. Re-Invoke~\cite{chen2024re} concatenates each synthetic query with the tool document, encodes the resulting texts separately, and averages their embeddings into a single augmented tool representation. Although this representation consolidates information from multiple query-shots, collapsing them into a single embedding obscures intent-specific distinctions and may weaken alignment with queries expressing different uses of the tool.

To preserve these distinct usage intents, we introduce \emph{Query-Shot Intent Fusion}, which groups query-shots by intent and retains a document-anchored prototype for each group. Each query-shot is mapped by a shared pretrained encoder $f_\theta$ to the representation $\mathbf{q}_{ij}=\operatorname{norm}(f_\theta(q_{ij}))$, where $\operatorname{norm}(\mathbf{x})=\mathbf{x}/\lVert\mathbf{x}\rVert_2$. To determine the number of intent clusters, multiple candidate counts are evaluated according to their semantic coverage. For each candidate count $K\in\{1,\ldots,\min\{K_{\max},M_i\}\}$, spherical $K$-means~\cite{dhillon2001concept} partitions the query-shot representations $\{\mathbf{q}_{ij}\}_{j=1}^{M_i}$ of tool $t_i$ into $K$ clusters with index sets $\{\mathcal{C}_{ik}^{(K)}\}_{k=1}^{K}$. The normalized mean direction of each cluster defines a candidate intent prototype:
\begin{equation}
\mathbf{e}_{ik}^{(K)}
=
\operatorname{norm}\!\left(
\sum_{j\in\mathcal{C}_{ik}^{(K)}}\mathbf{q}_{ij}
\right),
\quad k=1,\ldots,K.
\end{equation}

For each candidate $K$, every query-shot is matched to its most similar prototype, and the average of the resulting maximum cosine similarities defines the coverage score:
\begin{equation}
c_i(K)
=
\frac{1}{M_i}
\sum_{j=1}^{M_i}
\max_{1\leq k\leq K}
\mathbf{q}_{ij}^{\top}\mathbf{e}_{ik}^{(K)}.
\end{equation}
A larger $c_i(K)$ indicates that the candidate prototypes represent the query-shot set more closely. The final prototype count $K_i$ is therefore selected as the smallest candidate whose semantic coverage reaches the threshold $\gamma$:
\begin{equation}
K_i
=
\min\left\{
K:c_i(K)\geq\gamma
\right\}.
\end{equation}
Here, $\gamma$ specifies the required average coverage. If the threshold is not reached, the largest admissible candidate is used. After selecting $K_i$, we abbreviate $\mathcal{C}_{ik}^{(K_i)}$ and $\mathbf{e}_{ik}^{(K_i)}$ as $\mathcal{C}_{ik}$ and $\mathbf{e}_{ik}$, respectively.

The adaptive clustering captures distinct usage intents while averaging out phrasing-level variations within each cluster. Each resulting prototype is anchored to the tool document through the following weighted fusion:
\begin{equation}
\mathbf{d}_{ik}^*
=
\operatorname{norm}\!\left(
\alpha\mathbf{d}_i+(1-\alpha)\mathbf{e}_{ik}
\right),
\quad k=1,\ldots,K_i.
\end{equation}
The shared encoder represents the tool document as $\mathbf{d}_i=\operatorname{norm}(f_\theta(d_i))$, and $\alpha\in[0,1]$ controls the strength of the document anchor.

\subsection{Graph Hyperlink Expansion}
\label{sec:graph}

Although Query-Shot Augmentation enriches each tool independently, a multi-tool query may explicitly describe only some required tools and therefore have high direct similarity to them. Fulfilling the query may also require intermediate or supporting tools that are not explicitly mentioned but are closely related to these directly matched tools~\cite{qin2024toolllm,gao2026graft}. \emph{Graph Hyperlink Expansion} addresses this gap through training-free weighted propagation over structural relations at index time, allowing directly matched and supporting tools to share semantic information.

\subsubsection{Tool Graph Construction}

Building the tool graph by checking every tool pair for a collaborative relationship does not scale to large repositories. QS-Graph therefore leverages the dataset's existing three-level domain-category-tool hierarchy and restricts collaborative-relation assessment to the comparatively small set of tools within each category.

Formally, we represent the tool repository as a graph $\mathcal{G}=(\mathcal{V},\mathcal{E})$ with domain, category, and tool nodes. Its edge set contains hierarchical edges $\mathcal{E}_{\mathrm{hier}}$ that encode membership and collaborative edges $\mathcal{E}_{\mathrm{collab}}$ that connect tools capable of working together.

Hierarchical edges connect tools to categories and categories to domains. For each candidate tool pair, an LLM examines both tool documents and determines whether the tools work together.

Each tool node is initialized by aggregating its intent-specific representations according to their cluster support:
\begin{equation}
\mathbf{h}_{t_i}^{(0)}
=
\operatorname{norm}\!\left(
\sum_{k=1}^{K_i}
\frac{|\mathcal{C}_{ik}|}{M_i}\mathbf{d}_{ik}^*
\right).
\end{equation}
For each domain or category node $v$, let $x_v$ denote its textual information. This information may include its name or description. We define $\mathbf{s}_v=\operatorname{norm}(f_\theta(x_v))$. Let $\mathcal{T}(v)$ denote the descendant tools of $v$. We combine the node's own textual semantics with the mean representation of these tools:
\begin{equation}
\mathbf{h}_v^{(0)}
=
\operatorname{norm}\!\left(
\mathbf{s}_v+
\frac{1}{|\mathcal{T}(v)|}
\sum_{t_i\in\mathcal{T}(v)}\mathbf{h}_{t_i}^{(0)}
\right).
\end{equation}

Stacking the representations of all three node types produces the initial feature matrix $\mathbf{H}^{(0)}$ for offline propagation.

\subsubsection{Residual Graph Propagation}

To propagate information over the tool graph $\mathcal{G}$, we construct a symmetric weighted adjacency matrix $\mathbf{W}\in\mathbb{R}^{|\mathcal{V}|\times|\mathcal{V}|}$. The edge weight $[\mathbf{W}]_{uv}$ serves as a propagation gate for messages from node $u$ to node $v$. It is set to one for collaborative edges and to the nonnegative semantic similarity between endpoint representations for hierarchical edges:

\begin{equation}
[\mathbf{W}]_{uv}=
\begin{cases}
\max\!\left\{{\mathbf{h}_u^{(0)}}^{\top}\mathbf{h}_v^{(0)},0\right\},
   & (u,v)\in\mathcal{E}_{\mathrm{hier}}, \\
1, & (u,v)\in\mathcal{E}_{\mathrm{collab}}.
\end{cases}
\end{equation}

TGR~\cite{gao2025tool} adopts parameter-free GCN propagation with self-loops~\cite{kipf2016semi}. Because its effective self-weight depends on node degree, neighborhood information may dominate the original semantics of densely connected tools. Instead of adding self-loops, we preserve each node's representation through an explicit residual path while controlling the contribution of neighborhood information. The weighted adjacency matrix is first normalized as follows:
\begin{equation}
\overline{\mathbf{W}}
=
\mathbf{D}^{-1/2}
\mathbf{W}
\mathbf{D}^{-1/2},
\end{equation}
where $\mathbf{D}$ is the regularized diagonal degree matrix of $\mathbf{W}$, whose diagonal entries satisfy $[\mathbf{D}]_{uu}=\max\{\sum_v[\mathbf{W}]_{uv},\varepsilon\}$ for a small $\varepsilon>0$. We then update each node by adding a scaled neighborhood aggregate to its current representation:
\begin{equation}
\mathbf{H}^{(\ell)}
=
\mathbf{H}^{(\ell-1)}
+
\lambda\overline{\mathbf{W}}\mathbf{H}^{(\ell-1)},
\quad \ell=1,\ldots,L,
\end{equation}

where $\lambda\geq 0$ controls the contribution of neighborhood information, while the identity path explicitly preserves each node's current representation. After $L$ layers, $\mathbf{H}_{t_i}^{(L)}$ contains both the initial tool-level semantics and the information accumulated from graph-connected nodes.

Replacing all prototypes with the propagated tool-level representation would erase intent-specific distinctions, while adding the full representation to each prototype would duplicate the initial tool-level semantics. We therefore retain only the structural residual introduced by graph propagation:
\begin{equation}
\mathbf{g}_i
=
\mathbf{H}_{t_i}^{(L)}
-
\mathbf{H}_{t_i}^{(0)}.
\end{equation}
We inject this tool-level structural residual into each intent-specific representation:
\begin{equation}
\mathbf{h}_{ik}^*
=
\operatorname{norm}\!\left(
\mathbf{d}_{ik}^*+\beta\mathbf{g}_i
\right),
\quad k=1,\ldots,K_i,
\end{equation}
where $\beta\in[0,1]$ controls how much shared structural context enters each prototype. The direct path through $\mathbf{d}_{ik}^*$ anchors each intent; $\lambda$ controls message propagation within the graph, while $\beta$ controls its final influence on the prototypes. When $K_i=1$, the formulation reduces to a single graph-enhanced prototype.

\subsection{Retrieval}

At index time, the graph-aware tool representations $\{\mathbf{h}_{ik}^*\}_{k=1}^{K_i}$ are stored in a vector index. Domain and category nodes are used only for offline propagation. Given a query $q$, the encoder produces the normalized representation $\mathbf{q}=\operatorname{norm}(f_\theta(q))$. The relevance score between the query $q$ and each tool $t_i$ is computed as:
\begin{equation}
s(q,t_i)
=
\sum_{k=1}^{K_i}
\operatorname{softmax}_{k}\!\left(
\frac{\mathbf{q}^{\top}\mathbf{h}_{ik}^*}{\tau}
+\log p_{ik}
\right)
\mathbf{q}^{\top}\mathbf{h}_{ik}^*.
\end{equation}
Here, $p_{ik}=|\mathcal{C}_{ik}|/M_i$ denotes the cluster prior, and $\tau>0$ is the attention temperature.
Tools are ranked by $s(q,t_i)$, and the top-$K$ tools are returned. Online retrieval requires only one query encoding, vector search, and lightweight prototype aggregation, without LLM calls or graph traversal.


\begin{table*}[t]
\centering
\begingroup
\small
\setlength{\tabcolsep}{0pt}
\begin{tabular*}{\textwidth}{@{\extracolsep{\fill}}l*{12}{c}@{}}
\toprule
\multirow{2}{*}{\textbf{Method}} & \multicolumn{3}{c}{\textbf{Recall@$K$}} & \multicolumn{3}{c}{\textbf{Precision@$K$}} & \multicolumn{3}{c}{\textbf{NDCG@$K$}} & \multicolumn{3}{c}{\textbf{Completeness@$K$}} \\
\cmidrule(lr){2-4} \cmidrule(lr){5-7} \cmidrule(lr){8-10} \cmidrule(lr){11-13}
                & $K$=5 & $K$=10 & $K$=20 & $K$=5 & $K$=10 & $K$=20 & $K$=5 & $K$=10 & $K$=20 & $K$=5 & $K$=10 & $K$=20 \\
\midrule
BM25            & 51.84 & 59.38 & 66.14 & 22.91 & 13.31 & 7.43 & 48.01 & 51.15 & 53.33 & 37.01 & 46.93 & 55.08 \\
TF-IDF          & 55.71 & 63.23 & 69.90 & 24.79 & 14.12 & 7.86 & 51.15 & 54.22 & 56.40 & 40.78 & 51.07 & 58.22 \\
Dense baseline  & 61.81 & 72.44 & 80.25 & 26.80 & 15.90 & 8.84 & 56.80 & 61.23 & 63.75 & 45.42 & 59.85 & 70.51 \\
Dense+BM25      & 62.84 & 70.97 & 77.60 & 27.85 & 15.87 & 8.70 & 58.45 & 61.83 & 63.98 & 47.68 & 59.85 & 68.51 \\
Dense+Rerank    & 65.95 & 75.44 & 82.74 & 28.66 & 16.60 & 9.15 & 60.75 & 64.74 & 67.12 & 49.81 & 63.11 & 73.40 \\
TGR             & 61.06 & 72.08 & 80.50 & 26.57 & 15.91 & 8.89 & 53.14 & 57.77 & 60.46 & 52.95 & 68.51 & 77.67 \\
Re-Invoke$_{\text{syn}}$ & 67.15 & 76.51 & 82.91 & 29.06 & 16.78 & 9.18 & 62.35 & 66.28 & 68.42 & 50.82 & 63.86 & 72.77 \\
Re-Invoke$_{\text{sam}}$ & 79.51 & 87.20 & 91.56 & 35.16 & 19.56 & 10.29 & 73.88 & 77.16 & 78.58 & 68.63 & 81.81 & 88.21 \\
ToolLLM Retriever$^\dagger$ & \underline{84.23} & \underline{92.20} & \textbf{96.83} & \underline{37.39} & \underline{20.69} & \textbf{10.87} & \underline{79.18} & \underline{82.56} & \underline{84.07} & \underline{73.90} & \underline{87.95} & \textbf{94.60} \\
\midrule
QS-Graph$_{\text{syn}}$ & 74.05 & 83.42 & 87.89 & 32.65 & 18.63 & 9.85 & 68.82 & 72.76 & 74.23 & 63.61 & 77.54 & 84.07 \\
QS-Graph$_{\text{sam}}$ & \textbf{88.09} & \textbf{92.52} & \underline{95.21} & \textbf{39.37} & \textbf{20.90} & \underline{10.73} & \textbf{83.77} & \textbf{85.63} & \textbf{86.48} & \textbf{82.43} & \textbf{91.47} & \underline{94.35} \\
\bottomrule
\end{tabular*}
\endgroup
\caption{ToolBench retrieval results (\%). BGE-base-en-v1.5 is the default embedding model and Dense+Rerank additionally uses BGE-reranker-base. Best and second-best results are shown in \textbf{bold} and \underline{underlined}, respectively. Subscripts \textsc{syn} and \textsc{sam} denote synthetic and sampled query-shots. $^\dagger$ ToolLLM Retriever uses ToolBench-IR, a model fine-tuned on ToolBench.}
\label{tab:toolbench}
\end{table*}


\section{Experiments}
\label{sec:experiments}

\subsection{Experimental Setup}

\subsubsection{Datasets}

We evaluate QS-Graph on ToolBench~\cite{qin2024toolllm} and ToolRex. For ToolBench, we follow the original study's split protocol on the G1 subset, which comprises 10,439 APIs across diverse categories. Its test set includes 797 queries, 94.4\% of which require multiple ground-truth APIs, and retrieval is performed against the entire corpus rather than category-specific candidate sets.

To evaluate cross-domain generalization, we further use ToolRex~\cite{lu2026tools}, which contains 5,230 Web, 1,749 Code, and 982 Customized test queries. For all queries, retrieval is performed against a shared corpus of 44,453 tool documents spanning the three domains. ToolRex provides historical queries and their corresponding ground-truth tools, but only for the APIGen and ToolBench subsets in the Web domain.

\subsubsection{Metrics}

We report four retrieval metrics. Recall@$K$ measures the proportion of ground-truth tools in $\mathcal{T}^{+}(q)$ retrieved within the top-$K$ results, while Precision@$K$ measures the proportion of retrieved tools that belong to $\mathcal{T}^{+}(q)$. NDCG@$K$ additionally accounts for ranking positions by assigning greater weight to relevant tools ranked near the top. Following completeness-oriented tool retrieval~\cite{qu2024towards}, Completeness@$K$ equals 1 for a query if all tools in $\mathcal{T}^{+}(q)$ appear in the top-$K$ results and 0 otherwise. Each metric is computed per query and then averaged over all test queries. We evaluate all metrics at $K \in \{5, 10, 20\}$ on ToolBench, and report Recall@10, NDCG@10, and Completeness@10 on ToolRex.

\subsubsection{Baselines}

On ToolBench, we include the lexical retrievers BM25~\cite{robertson2009probabilistic} and TF-IDF~\cite{tf2010itf}. The dense baseline encodes the tool documents with BGE-base-en-v1.5. Dense+BM25 combines its scores with BM25 after min-max normalization using equal weights, and Dense+Rerank reranks its top 50 candidates with BGE-reranker-base~\cite{xiao2024c}. We further compare with Re-Invoke~\cite{chen2024re}, which expands tool documents with synthetic queries, TGR~\cite{gao2025tool}, which propagates representations over a tool dependency graph, and the ToolLLM Retriever~\cite{qin2024toolllm}, a supervised retriever fine-tuned on ToolBench.

On ToolRex, we reuse BM25 and TF-IDF as lexical baselines and evaluate pretrained Qwen3-Embedding models at the 0.6B, 4B, and 8B scales~\cite{zhang2025qwen3embedding}. We additionally compare with the ToolRex Retriever~\cite{lu2026tools}, which fine-tunes the 0.6B and 4B Qwen3-Embedding models to obtain Tool-Embed-0.6B and Tool-Embed-4B, respectively.


\begin{table*}[t]
\centering
\begingroup
\small
\setlength{\tabcolsep}{0pt}
\begin{tabular*}{\textwidth}{@{\extracolsep{\fill}}ll*{12}{c}@{}}
\toprule
\multirow{2}{*}{\textbf{Method}} & \multirow{2}{*}{\textbf{Embedding Model}} & \multicolumn{3}{c}{\textbf{Web}} & \multicolumn{3}{c}{\textbf{Code}} & \multicolumn{3}{c}{\textbf{Customized}} & \multicolumn{3}{c}{\textbf{Avg.}} \\
\cmidrule(lr){3-5} \cmidrule(lr){6-8} \cmidrule(lr){9-11} \cmidrule(lr){12-14}
 & & R@10 & N@10 & C@10 & R@10 & N@10 & C@10 & R@10 & N@10 & C@10 & R@10 & N@10 & C@10 \\
\midrule
BM25                    & \multicolumn{1}{c}{--} & 39.62 & 30.88 & 30.40 & 31.89 & 25.24 & 29.10 & 21.99 & 19.36 & 14.15 & 31.17 & 25.16 & 24.55 \\
TF-IDF                  & \multicolumn{1}{c}{--} & 41.68 & 31.31 & 31.93 & 23.75 & 16.25 & 20.93 & 26.45 & 22.65 & 14.05 & 30.63 & 23.40 & 22.30 \\
\multirow{3}{*}{Dense baseline}  & Qwen3-Embedding-0.6B & 54.32 & 43.43 & 42.98 & 45.39 & 33.96 & 42.71 & 36.73 & 31.62 & 23.12 & 45.48 & 36.34 & 36.27 \\
 & Qwen3-Embedding-4B   & 54.65 & 43.12 & 43.86 & 54.56 & 41.80 & 51.06 & 39.68 & 33.30 & 24.95 & 49.63 & 39.41 & 39.96 \\
 & Qwen3-Embedding-8B   & 54.07 & 43.04 & 42.87 & 55.27 & 41.79 & 52.20 & 40.53 & 33.74 & 25.56 & 49.96 & 39.52 & 40.21 \\
\multirow{2}{*}{ToolRex Retriever$^\dagger$} & Tool-Embed-0.6B & 60.49 & 48.33 & 49.37 & 40.50 & 29.93 & 37.79 & 39.02 & 34.09 & 23.22 & 46.67 & 37.45 & 36.79 \\
 & Tool-Embed-4B   & 62.65 & 50.87 & 51.51 & 46.18 & 35.00 & 42.60 & 41.03 & 36.53 & 24.13 & 49.95 & 40.80 & 39.41 \\
\midrule
\multirow{2}{*}{QS-Graph$_{\text{syn}}$} & Qwen3-Embedding-0.6B & \underline{64.36} & \underline{52.75} & \underline{55.12} & \underline{59.24} & \underline{44.65} & \underline{58.38} & \underline{44.20} & \underline{37.45} & \textbf{26.48} & \underline{55.93} & \underline{44.95} & \underline{46.66} \\
 & Qwen3-Embedding-4B   & \textbf{66.21} & \textbf{54.72} & \textbf{56.65} & \textbf{65.57} & \textbf{51.28} & \textbf{64.89} & \textbf{45.49} & \textbf{38.70} & \underline{26.37} & \textbf{59.09} & \textbf{48.23} & \textbf{49.30} \\
\bottomrule
\end{tabular*}
\endgroup
\caption{ToolRex retrieval results (\%) across three domains. R@10, N@10, and C@10 denote Recall@10, NDCG@10, and Completeness@10, respectively. Best in \textbf{bold}, second-best \underline{underlined}. $^\dagger$ The ToolRex Retriever uses Tool-Embed, fine-tuned from Qwen3-Embedding for tool retrieval; QS-Graph uses synthetic query-shots without embedding model fine-tuning.}
\label{tab:toolrex}
\end{table*}

\subsection{Main Results}

\subsubsection{Results on ToolBench}

Table~\ref{tab:toolbench} shows that query-shot enrichment substantially improves retrieval. Re-Invoke already outperforms the dense baseline across all metrics under both synthetic and sampled query-shots. This consistent improvement indicates that query-shot enrichment improves alignment between user queries and tool documents. Sampled query-shots consistently outperform their synthetic counterparts, indicating that historical query-tool associations provide more informative enrichment when available.

QS-Graph consistently outperforms Re-Invoke across all metrics under both query-shot sources, with particularly large gains in Completeness@$K$. These gains indicate that combining intent-preserving query-shot fusion with structural enrichment improves the recovery of complete tool sets near the top of the ranking. Without fine-tuning the embedding model, QS-Graph$_{\text{sam}}$ surpasses the supervised ToolLLM Retriever across all four metrics at $K=5$ and $K=10$. It ranks second in Recall, Precision, and Completeness and first in NDCG for $K=20$.

\subsubsection{Results on ToolRex}

Table~\ref{tab:toolrex} shows that QS-Graph achieves state-of-the-art performance under the shared-corpus setting of 44,453 tool documents. QS-Graph with Qwen3-Embedding-0.6B and Qwen3-Embedding-4B both outperform their corresponding pretrained embedding baselines and the fine-tuned ToolRex Retriever across tools in the Web, Code, and Customized domains.

The ToolRex Retriever is fine-tuned only on historical query-tool pairs from the APIGen and ToolBench subsets in the Web domain~\cite{lu2026tools}. Its improvements are therefore concentrated on Web tools, with weaker transfer to tools in the Code and Customized domains. In contrast, QS-Graph uses synthetic query-shots without fine-tuning the embedding model and improves performance consistently across all three domains, demonstrating strong cross-domain generalization. Scaling the backbone from 0.6B to 4B further improves Recall@10 and NDCG@10 in every domain, with the largest gains on Code.




\subsection{Ablation Study}

Table~\ref{tab:ablation_component} shows that the effect of Graph Hyperlink Expansion depends strongly on the query-shot source. With synthetic query-shots, graph expansion improves all four metrics and raises Completeness@10 by 12.42 percentage points. With sampled query-shots, the corresponding gain is only 3.01 percentage points, as the query-shot-only variant is already strong. This contrast suggests that structural propagation is most beneficial when query-shots provide weaker semantic evidence, while offering smaller marginal gains when informative historical query-tool associations are available.

\begin{table}[ht]
\centering
\begingroup
\small
\setlength{\tabcolsep}{1.5pt}
\begin{tabular*}{\columnwidth}{@{\extracolsep{\fill}}lcccccc@{}}
\toprule
\textbf{Variant}    & \textbf{QSA} & \textbf{GHE} & \textbf{R@10} & \textbf{P@10} & \textbf{N@10} & \textbf{C@10} \\
\midrule
Dense baseline      & -- & -- & 72.44 & 15.90 & 61.23 & 59.85 \\
QS-Graph w/o QSA    & -- & $\bullet$ & 76.23 & 16.85 & 64.49 & 70.51 \\
\midrule
QS-Graph$_{\text{syn}}$ w/o GHE   & $\bullet$ & -- & 77.61 & 17.03 & 66.79 & 65.12 \\
QS-Graph$_{\text{sam}}$ w/o GHE  & $\bullet$ & -- & 91.30 & 20.55 & 83.65 & 88.46 \\
\midrule
QS-Graph$_{\text{syn}}$           & $\bullet$ & $\bullet$ & 83.42 & 18.63 & 72.76 & 77.54 \\
QS-Graph$_{\text{sam}}$          & $\bullet$ & $\bullet$ & \textbf{92.52} & \textbf{20.90} & \textbf{85.63} & \textbf{91.47} \\
\bottomrule
\end{tabular*}
\endgroup
\caption{Component ablation of QS-Graph on ToolBench. QSA denotes Query-Shot Augmentation, GHE denotes Graph Hyperlink Expansion, and $\bullet$ indicates that a component is enabled.}
\label{tab:ablation_component}
\end{table}

\subsection{Query-Shot Scale}

\begin{figure}[ht]
\centering
\includegraphics[width=\columnwidth]{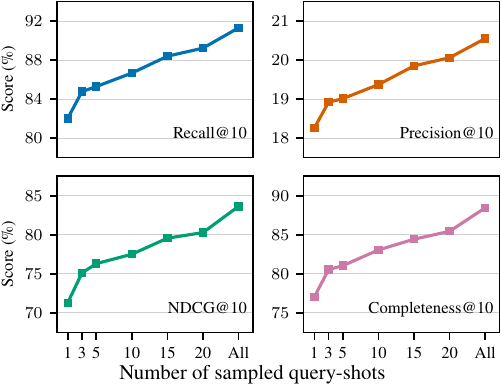}
\caption{Effect of the number of sampled query-shots on ToolBench. \emph{All} uses all available historical query-shots for each tool.}
\label{fig:ablation_source}
\end{figure}

Figure~\ref{fig:ablation_source} examines the effect of the number of sampled query-shots. Even one shot improves over the dense baseline, and all four metrics increase as more shots are added. Using all available query-shots achieves the best results, showing that Query-Shot Augmentation benefits from accumulating historical query-tool associations.

\subsection{Query-Shot Fusion Strategy}

To evaluate the benefit of preserving intent-specific prototypes, Graph Hyperlink Expansion is disabled, and Query-Shot Intent Fusion is compared with a Re-Invoke-style text-concatenation baseline (Text Concat)~\cite{chen2024re}, as shown in Table~\ref{tab:ablation_aggregation}. For each query-shot, this baseline concatenates the query-shot with the corresponding tool document, encodes each concatenated text independently, and uniformly pools the resulting embeddings into a single tool representation. Both strategies use the same BGE-base-en-v1.5 backbone and query-shots. Query-Shot Intent Fusion outperforms Text Concat under both query-shot sources, with larger gains in the sampled setting. This result indicates that retaining document-anchored intent prototypes better preserves diverse request semantics than uniformly pooling all query-shots into one representation.

\begin{table}[ht]
\centering
\begingroup
\small
\setlength{\tabcolsep}{2pt}
\begin{tabular*}{\columnwidth}{@{\extracolsep{\fill}}llcccc@{}}
\toprule
\textbf{Source} & \textbf{Strategy} & \textbf{R@10} & \textbf{P@10}
& \textbf{N@10} & \textbf{C@10} \\
\midrule
\multicolumn{1}{c}{--} & Dense baseline & 72.44 & 15.90 & 61.23 & 59.85 \\
\midrule
\multirow{2}{*}{Synthetic}
& Text Concat & 75.36 & 16.52 & 65.88 & 62.36 \\
& Intent Fusion (ours) & \textbf{77.61} & \textbf{17.03} & \textbf{66.79} & \textbf{65.12} \\
\midrule
\multirow{2}{*}{Sampled}
& Text Concat & 86.03 & 19.30 & 76.43 & 80.18 \\
& Intent Fusion (ours) & \textbf{91.30} & \textbf{20.55} & \textbf{83.65} & \textbf{88.46} \\
\bottomrule
\end{tabular*}
\endgroup
\caption{Comparison of query-shot fusion strategies without Graph Hyperlink Expansion. Synthetic results use three shots per tool; sampled results use all available training shots.}
\label{tab:ablation_aggregation}
\end{table}

\subsection{Graph Propagation Strategy}

To isolate the propagation strategy, we disable Query-Shot Augmentation and compare Residual Graph Propagation with the dense baseline and the self-loop graph convolution used by TGR~\cite{gao2025tool}, as shown in Table~\ref{tab:ablation_propagation}.

\begin{table}[ht]
\centering
\begingroup
\small
\begin{tabular*}{\columnwidth}{@{\extracolsep{\fill}}lcccc@{}}
\toprule
\textbf{Method} & \textbf{R@10} & \textbf{P@10} & \textbf{N@10} & \textbf{C@10} \\
\midrule
Dense baseline & 72.44 & 15.90 & 61.23 & 59.85 \\
TGR & 72.08 & 15.91 & 57.77 & 68.51 \\
RGP (ours) & \textbf{76.23} & \textbf{16.85} & \textbf{64.49} & \textbf{70.51} \\
\bottomrule
\end{tabular*}
\endgroup
\caption{Comparison of graph propagation strategies without Query-Shot Augmentation. RGP denotes Residual Graph Propagation.}
\label{tab:ablation_propagation}
\end{table}

TGR improves Completeness@10 but reduces Recall@10 and NDCG@10 relative to the dense baseline, whereas RGP improves all four metrics over both baselines. This comparison shows the benefit of explicit self-retention when incorporating neighborhood information.

\subsection{Generalization to a Fine-Tuned Model}

QS-Graph is applied to ToolBench-IR~\cite{qin2024toolllm} without further fine-tuning to evaluate whether it can further improve retrieval performance. As shown in Table~\ref{tab:ablation_cross_model}, both QS-Graph$_{\text{syn}}$ and QS-Graph$_{\text{sam}}$ outperform the ToolBench-IR baseline across all four metrics. These results demonstrate that QS-Graph complements supervised fine-tuning.

\begin{table}[ht]
\centering
\begingroup
\small
\setlength{\tabcolsep}{2pt}
\begin{tabular*}{\columnwidth}{@{\extracolsep{\fill}}lcccc@{}}
\toprule
\textbf{Method} & \textbf{R@10} & \textbf{P@10} & \textbf{N@10} & \textbf{C@10} \\
\midrule
ToolBench-IR & 92.20 & 20.69 & 82.56 & 87.95 \\
\midrule
Query-Shot$_{\text{syn}}$ & 92.28 & 20.72 & 82.93 & 86.83 \\
QS-Graph$_{\text{syn}}$ & 93.93 & 21.15 & 84.60 & 91.34 \\
\midrule
Query-Shot$_{\text{sam}}$ & 97.05 & 21.86 & \textbf{90.51} & 95.48 \\
QS-Graph$_{\text{sam}}$ & \textbf{97.85} & \textbf{22.06} & 90.28 & \textbf{97.37} \\
\bottomrule
\end{tabular*}
\endgroup
\caption{Results with ToolBench-IR, a model fine-tuned on ToolBench. QS-Graph is applied without further fine-tuning.}
\label{tab:ablation_cross_model}
\end{table}



\section{Conclusion}
\label{sec:conclusion}

We introduced QS-Graph, a training-free framework that improves large-scale tool retrieval through complementary textual and structural enrichment. Query-Shot Intent Fusion preserves diverse usage intents as document-anchored prototypes, while Residual Graph Propagation injects relational evidence without erasing intent-specific semantics. Experiments on ToolBench and ToolRex show that QS-Graph is competitive with supervised retrieval on ToolBench and achieves state-of-the-art performance across the three ToolRex domains. Ablations further confirm the complementary benefits of query-shot enrichment and graph propagation. Future work will explore task-adaptive tool retrieval, where agents assess whether retrieved tools suffice for a task and iteratively retrieve and replan when needed.

\section*{Acknowledgments}

This work was supported by the National Natural Science Foundation of China (Grants No.62506015, No.U25A20432, No.62572080, and No.62101079), the Sichuan Science and Technology Program (Grant No.2025YFHZ0084), and the Venture and Innovation Support Program for Chongqing Overseas Returnees under Grant cx2021012.

\bibliography{references}


\end{document}